\documentclass[letterpaper]{article} 
\usepackage[preprint]{aaai2027} 
\usepackage[hyphens]{url}  
\usepackage{graphicx} 
\usepackage{amsmath}
\usepackage[table]{xcolor}
\usepackage{amssymb}
\def\UrlFont{\rm}  
\usepackage{natbib}  
\usepackage{caption} 
\usepackage{algorithm}
\usepackage{algorithmic}

\usepackage{newfloat}
\usepackage{listings}
\usepackage{multirow}
\DeclareCaptionStyle{ruled}{labelfont=normalfont,labelsep=colon,strut=off} 
\floatstyle{ruled}
\newfloat{listing}{tb}{lst}{}
\floatname{listing}{Listing}

\usepackage{booktabs}

\title{Time Tells Difference: Temporal Mahalanobis-Guided Token Pruning in Large Video-Language Models}
\author{
Zhe Liu\textsuperscript{1,*},
Yuxuan Liang\textsuperscript{1,*},
Xu Li\textsuperscript{1},
Xiaolei Chen\textsuperscript{1},
Haotian Chen\textsuperscript{1},
Rui Zhu\textsuperscript{1},
Wenjuan Meng\textsuperscript{1},\\
Bohan Zhang\textsuperscript{1},
Haiyang Yu\textsuperscript{1},
Fan Shi\textsuperscript{1,2,\ensuremath{\dagger}},
Xiangyang Xue\textsuperscript{1,\ensuremath{\dagger}}
}

\affiliations{
\textbf{
\textsuperscript{1}Fudan University, Shanghai, China.
\textsuperscript{2}Fuzhou University, Fuzhou, China.
}\\[0.5em]
\textsuperscript{*}Equal Contribution
\quad
\textsuperscript{\ensuremath{\dagger}}Corresponding Author
}

\begin{document}

\maketitle

\begin{abstract}
Video Large Language Models (Video-LLMs) have shown strong capabilities in video understanding, but their inference cost increases rapidly with the number of input frames and visual tokens. Compared with static images, videos contain richer temporal dynamics as well as substantial spatial and temporal redundancy, making efficient token compression essential for scalable reasoning. We propose \textbf{TimeTD}, a training-free video token compression method that performs adaptive frame-wise budget allocation and intra-frame token selection under a fixed compression ratio. Specifically, we first measure frame-level temporal novelty using a bounded Hellinger score between the current-frame token distribution and the accumulated history, and use it to allocate frame-wise token budgets.  We then rank tokens within each frame using Mahalanobis distance and retain the most discriminative ones for downstream reasoning. This design enables the model to preserve more tokens for structurally informative frames while filtering redundant content within each frame. We integrate the method into LLaVA-OneVision and LLaVA-Video in a plug-and-play manner, and evaluate it on LongVideoBench, Video-MME, NExT-QA, and MVBench. Remarkably, under a 25\% token budget, it achieves 101.0\% performance retention on LLaVA-OneVision, highlighting the effectiveness of jointly modeling inter-frame heterogeneity and intra-frame token distinctiveness for efficient Video-LLM inference.
\end{abstract}

\begin{figure*}[t]
    \centering
    \includegraphics[width=0.9\textwidth]{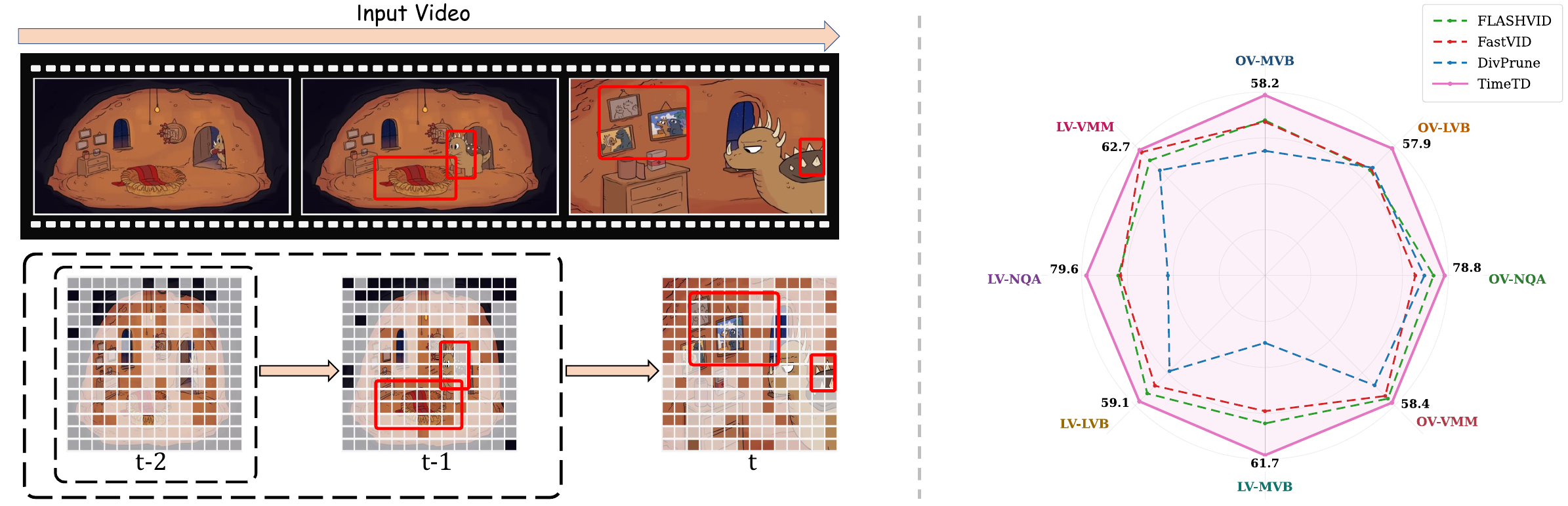}
    \caption{
        \textbf{Left:} Overview of TimeTD, which accelerates Video-LLM
        inference by retaining only the most informative tokens in each frame.
        \textbf{Right:} Radar-chart comparison with existing token-pruning
        methods, demonstrating that TimeTD achieves strong performance
        retention across multiple benchmarks.
    }
    \label{fig:intro}
\end{figure*}

\section{Introduction}
In recent years, Large Language Models (LLMs) have demonstrated remarkable capabilities in natural language processing, which have further inspired the development of Video Large Language Models (Video-LLMs) that extend such abilities to video understanding ~\cite{lillava,zhangllava,lin2024video,tang2025video,shu2025video}. Compared with static images, videos continuously capture scene dynamics, object interactions, and event evolution over extended temporal horizons, thereby offering richer information and greater application potential in tasks such as video question answering, long-video understanding, event reasoning, and temporal localization   ~\cite{liang2026pyramid,ye2025atp,dhouib2025pact,shaosurvey,cao2025survey}. By integrating multi-frame visual perception with language-based reasoning, Video-LLMs enable fine-grained semantic understanding of dynamic visual content across both spatial and temporal dimensions.
However, this capacity comes at a substantial computational cost. A video is composed of numerous consecutive frames, each of which produces a long sequence of visual tokens. Since all visual tokens must be processed by the LLM, Video-LLMs often suffer from high memory consumption, increased inference latency, and limited scalability, especially in long-video scenarios ~\cite{huang2025prunevid,song2024moviechat}.

To alleviate the inference bottleneck caused by the excessive number of visual tokens, a growing body of work has proposed visual token compression methods, many of which have demonstrated promising effectiveness in image-centric or general multimodal settings~\cite{liang2026pyramid,chen2024image,yang2025visionzip,ye2025atp,dhouib2025pact,resprune}. However, most of these methods are developed under the assumption of static visual inputs. In video understanding, the core challenge lies not only in recognizing what appears in individual frames, but also in capturing how visual content evolves over time. Therefore, uniform or static saliency-based pruning may preserve visually salient yet temporally redundant content, while discarding temporally informative tokens that are crucial for modeling motion patterns, scene transitions, and event progression.~\cite{kumar2025language,liu2025keyframe} To address this issue, recent studies have begun to explore token compression strategies tailored to video inputs, such as frame sampling, frame importance estimation, dynamic budget allocation, and token merging~\cite{fanflashvid,shenfastvid,huang2025prunevid,liless,jiang2025storm,dynamic-vlm,kumar2025language,liu2025keyframe,moprune}. Although these methods empirically improve performance, they do not explicitly assess whether a token provides novel temporal information beyond the historical context. This limitation is particularly pronounced in long-video scenarios, where the most informative tokens are not necessarily the most locally
salient, but those that introduce meaningful changes relative to prior
observations and update the temporal context.

To address this limitation, we propose \textbf{TimeTD}, a training-free video token compression method that models temporal novelty with respect to historical context, as shown in Fig.~\ref{fig:intro} left. TimeTD consists of two stages. First, we dynamically allocate token budgets across frames according to
their distributional novelty relative to the accumulated history, assigning
more tokens to frames that introduce larger temporal changes. Second, within each frame, we select tokens based on temporal Mahalanobis novelty, which measures the deviation of a candidate token from the historical token distribution accumulated from previous frames. In this way, TimeTD preserves tokens that contribute incremental temporal information, rather than merely retaining locally salient but potentially redundant visual content. This framework can be integrated into existing Video-LLMs without additional training. Extensive experiments on multiple Video-LLMs and video understanding benchmarks demonstrate that our method achieves strong performance under constrained token budgets, highlighting the importance of modeling temporal novelty for video token compression, as shown in Fig.~\ref{fig:intro} right. Our main contributions are summarized as follows:
\begin{itemize}
    \item We propose a plug-and-play, training-free video token compression framework for Video-LLMs, which can apply to existing models without architectural changes or additional training.
    \item We introduce a dynamic token budget allocation strategy and a temporal Mahalanobis novelty-based token selection mechanism and it achieves a better trade-off between computational efficiency and temporal information preservation.
    \item We conduct extensive experiments on multiple Video-LLMs and video understanding benchmarks, demonstrating the effectiveness of the proposed method under constrained token budgets.
\end{itemize}

\section{Related Works}

\subsection{Video Large Language Models}

The remarkable success of Large Language Models (LLMs) has led to a growing trend of extending their
powerful reasoning capabilities to video understanding, giving
rise to Video Large Language Models (Video-LLMs)~\cite{maaz2024video,lin2024video,alayrac2022flamingo,liu2023visual,gswa}. Existing Video-LLMs typically encode multi-frame videos into sequences of visual tokens and align them with large language models, thereby enabling capabilities such as video question answering, event reasoning, and long-video understanding~\cite{yang2024qwen2,lin2024video,zhangllava,lillava,enar}. However, compared with image inputs, videos consist of a large number of consecutive frames, causing the number of visual tokens to grow rapidly with video duration. This heavy token load substantially leads to higher computational and memory overhead during inference~\cite{bertasius2021space,song2024moviechat,dao2022flashattention,svubench}. Therefore, how to compress visual tokens while preserving video semantics and temporal information has become a key problem for improving the efficiency of Video-LLMs.

\subsection{Token Pruning in VLLMs}

To alleviate the substantial computational overhead of video inputs, recent studies have explored visual token compression for Video-LLMs. Existing methods mainly reduce redundancy through 1) frame-level sampling, selection, or merging~\cite{11093039,tang2025adaptive,liang2024keyvideollm,earlytom}; 2) token-level importance estimation and pruning~\cite{tao2025dycoke,kumar2025language}; or 3) spatio-temporal token merging and aggregation~\cite{liu2025video,hyun2025multi,liu2025keyframe,aot,hero}. However, these methods generally identify redundancy based on saliency or similarity, rather than explicitly measuring the incremental information of a token relative to historical context. In contrast, our method uses temporal Mahalanobis distance to quantify token novelty and preserve informative content.

\section{Method}
\begin{figure*}[t]
    \centering
    \includegraphics[width=0.95\textwidth]{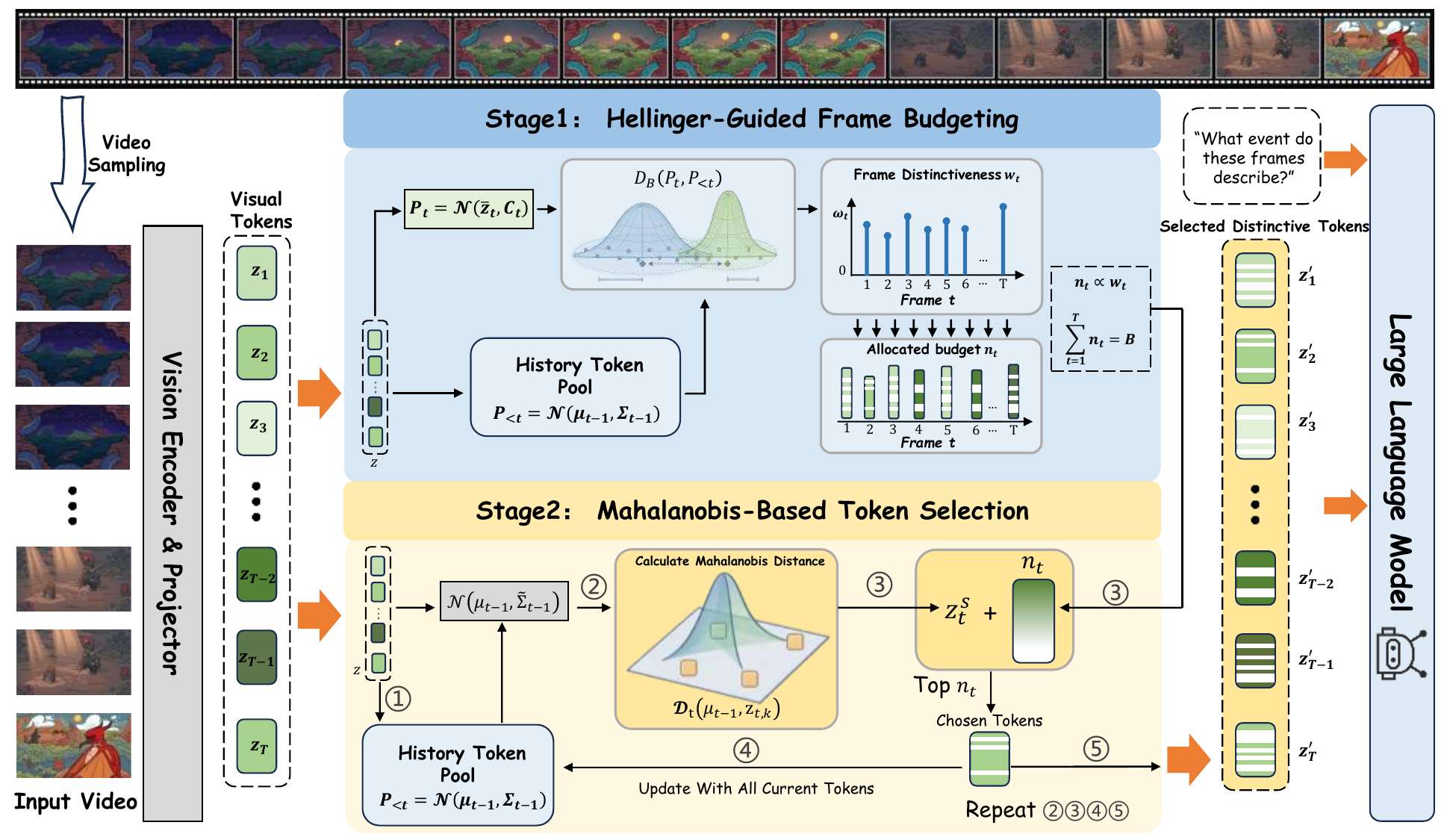}
    \caption{\textbf{Overview of TimeTD.}
TimeTD compresses video tokens in two stages before the LLM.  For the first frame, a fixed quota and saliency-based
token selection are applied. For each subsequent frame, Stage 1 measures each frame's distributional novelty against the history and assigns a bounded frame-wise token quota. Stage 2 ranks current-frame tokens by their Mahalanobis distances from the historical distribution, retains the top-$n_t$ tokens, and updates the history with the current-frame tokens. The retained tokens are concatenated and fed to the LLM for downstream video understanding.
}
    \label{fig:overall}
\end{figure*}

In this section, we first describe the dynamic token budget allocation in Sec.~\ref{subsec:budget-Allocation}, followed by the Mahalanobis-based token selection in Sec.~\ref{subsec:token-selection}. The overall framework of our method is shown in Fig.~\ref{fig:overall}.

\subsection{Historical Token Pool} 

Given a $T$-frame video, we denote that the $t$-th frame is converted to $K$ visual tokens $Z_t=\{z_{t,1},\ldots,z_{t,K}\}$ via the vision encoder, where $z_{t,k}\in\mathbb{R}^{D}$. To capture temporal evolution of history tokens for the video, we introduce latent variables $\{\theta_t\}_{t=0}^T$, where $\theta_t\in\mathbb{R}^D$ represents the semantic center of the token pool up to time $t$. We initialize $\theta_0\sim\mathcal N(0,I)$ and assume each token is generated independently from the current latent center, i.e., $p(z_{t,k}\mid\theta_t)=\mathcal N(\theta_t,C_t)$. The diagonal covariance matrix $C_t\in\mathbb{R}^{D\times D}$ is treated as a fixed parameter conditioned on the observed tokens $Z_t$:
\begin{equation}
    C_t = \mathrm{diag}\left(
    \frac{1}{K}\sum_{k=1}^K
    \left(z_{t,k}-\bar{z}_{t}\right)^2
    \right),
    \,\,
    \bar{z}_{t}=\frac{1}{K}\sum_{k=1}^K z_{t,k}.
\end{equation}
Under this Gaussian model, the posterior remains Gaussian,
$q(\theta_t\mid Z_{\le t})=\mathcal N(\mu_t,\Sigma_t)$, and admits
the recursive updates
\begin{equation}
\begin{gathered}
    \Sigma_t^{-1}=\Sigma_{t-1}^{-1}+KC_t^{-1}, \\
    \mu_t=\Sigma_t\left(
    \Sigma_{t-1}^{-1}\mu_{t-1}
    +C_t^{-1}\sum_{k=1}^K z_{t,k}
    \right).
\end{gathered}
\end{equation}
Given the historical tokens $Z_{<t}$, the predictive distribution
$q(s\mid Z_{<t})$ measures how well a token $s$ can be
explained by history. Marginalizing $\theta_{t-1}$ gives
\begin{equation}
\begin{gathered}
    q(s\mid Z_{<t})
    = \int q(s\mid\theta_{t-1})
    q(\theta_{t-1}\mid Z_{<t})\,d\theta_{t-1} \\
    \quad
    = \mathcal N(\mu_{t-1},\tilde{\Sigma}_{t-1})
    = \mathcal N(\mu_{t-1},\Sigma_{t-1}+C_t).
\end{gathered}
\label{eq:predictive-likelihood}
\end{equation}
Tokens with high predictive likelihood are well explained by the historical token pool and thus contain less novel information, whereas tokens with low likelihood are less predictable and more temporally distinctive.

\subsection{Temporal Hellinger-Guided Frame-wise Quota Allocation}
\label{subsec:budget-Allocation}

Since video frames vary in the amount of novel information introduced over time, we quantify frame-level temporal novelty by comparing each frame's token distribution with the history to allocate the global token budget. Using the Gaussian model of history tokens, the token distribution of the current frame is $P_t=\mathcal N(\bar z_t,C_t)$, and the historical predictive token distribution is $P_{<t}=\mathcal N(\mu_{t-1},\Sigma_{t-1}+C_t)$. Intuitively, $P_{<t}$ characterizes the token distribution predicted from the historical latent center under the current-frame covariance $C_t$, while $P_t$ characterizes the current frame. A frame is considered temporally novel when its token distribution either shifts away from the history or exhibits a different feature-spread pattern. Letting $\Gamma_t=(2C_t+\Sigma_{t-1})/2$, we quantify these two types of changes using the Bhattacharyya distance:
\begin{equation}
\begin{aligned}
D_{\mathrm B}(P_t,P_{<t}) ={}& \frac{1}{8} (\bar z_t-\mu_{t-1})^\top \Gamma_t^{-1} (\bar z_t-\mu_{t-1}) \\
& + \frac{1}{2} \log \frac{\det\Gamma_t} {\sqrt{\det C_t\det(\Sigma_{t-1}+C_t)}}.
\end{aligned}
\end{equation}
The Bhattacharyya distance jointly captures the distributional shift and feature dispersion difference between the current frame and its history. Larger distances indicate higher temporal novelty. To obtain a bounded frame-level novelty score, we define
\begin{equation}
    s_t = 1-\exp\left(-{D_{\mathrm B}(P_t,P_{<t})/D}\right),
    \quad t=2,\ldots,T.
\end{equation}
The score satisfies $s_t\in[0,1)$. A larger $s_t$ indicates that the current frame introduces more history-unexplained visual information.

For the subsequent frames, we transform the novelty scores into normalized allocation weights using
\begin{equation}
w_t = \frac{\exp(s_t)} {\sum_{j=2}^{T}\exp(s_j)}, \quad t=2,\ldots,T,
\end{equation}
Given a total token budget $B$, we assign the first frame the rounded average quota $B/T$, since no historical reference is available. The remaining budget is allocated as:
\begin{equation}
\begin{gathered}
\tilde n_t = (B-n_1)w_t, \quad t=2,\ldots,T, \\
n_t \in\mathbb Z, \quad 0\leq n_t\leq K, \quad \sum_{t=1}^{T}n_t=B.
\end{gathered}
\end{equation}
The resulting quota $n_t$ determines how many tokens are retained from frame $t$, while the tokens retained from each subsequent frame are selected using the historical Mahalanobis novelty criterion introduced in the following subsection.

\subsection{Mahalanobis-Based Token Selection}
\label{subsec:token-selection}

We formulate video token selection as a Variational Information Bottleneck (VIB) problem over temporal sequences. Given a fixed token budget, the objective is to select a subset that maximally preserves the information of the original sequence. We perform frame-wise selection according to the predictability of each token under the historical distribution. The corresponding information-theoretic interpretation is presented in the next section.

\noindent\textbf{Token Selection via Mahalanobis Distance.} According to Equation \ref{eq:predictive-likelihood}, the predictive distribution of $s\in Z_t$ is
\begin{equation}
    \log q(s\mid Z_{<t})
    =-\frac12(s-\mu_{t-1})^\top
    \tilde{\Sigma}_{t-1}^{-1}(s-\mu_{t-1})
    +\mathrm{C},
\end{equation}
where $\mathrm{C}$ is independent of $s$. We define the token score as
\begin{equation}
    d_t(s)
    =(s-\mu_{t-1})^\top
    \tilde{\Sigma}_{t-1}^{-1}(s-\mu_{t-1}),
\end{equation}
which corresponds to the Mahalanobis distance. For each frame $Z_t$,
we retain the top-$n_t$ tokens with the highest scores to form $S_t$.
The selected subsets are aggregated across frames to form the
token sequence $S$. This criterion favors tokens that are least
predictable from the historical distribution.

For the first frame, where no historical distribution is available,
we compute its average-pooled prototype
\begin{equation}
    q_1=\frac{1}{K}\sum_{k=1}^{K} z_{1,k},
\end{equation}
and measure the cosine similarity between each token and the prototype:
\begin{equation}
    r_{1,k}
    =\frac{q_1^\top z_{1,k}}
    {\|q_1\|\,\|z_{1,k}\|}.
\end{equation}
We retain the top-$n_1$ tokens according to $r_{1,k}$ to form $S_1$.

\newcommand{\venue}[1]{\textcolor{gray}{\scriptsize(#1)}}

\begin{table*}[t]
\centering
\small
\setlength{\tabcolsep}{4.3pt}
\renewcommand{\arraystretch}{1.1}
\begin{tabular}{lc|cccccccc|c}
\toprule
\multirow{2}{*}{\textbf{Method}}
& \multirow{2}{*}{\textbf{$R$ (\%)}}
& \multirow{2}{*}{\textbf{MVBench}}
& \multirow{2}{*}{\textbf{LongVideo}}
& \multirow{2}{*}{\textbf{NextQA}}
& \multicolumn{4}{c}{\textbf{VideoMME}}
& \multirow{2}{*}{\textbf{Avg. Score}}
& \multirow{2}{*}{\textbf{Avg. acc.(\%)}} \\
\cmidrule(lr){6-9}
& & & & & \textbf{Overall} & \textbf{Short}
& \textbf{Medium} & \textbf{Long} & & \\
\midrule

+Baseline & 100
& 56.9 & 56.4 & 79.0
& 58.6 & 70.3 & 56.6 & 48.8
& 62.7 & 100.0 \\
\midrule

+DyCoke \venue{CVPR 2025} & 32.1
& 56.3 & 56.6 & 78.9
& 57.1 & 68.1 & 56.7 & 46.7
& 62.2 & 99.2 \\

+FastV \venue{ECCV 2024} & 25
& 54.7 & 55.5 & 78.1
& 56.2 & 68.0 & 54.6 & 46.0
& 61.1 & 97.4 \\

+SparseVLM \venue{ICML 2025} & 25
& 56.4 & 53.9 & 76.2
& 57.3 & 68.4 & 55.2 & 48.1
& 61.0 & 97.2 \\

+VisionZip \venue{CVPR 2025} & 25
& 53.7 & 51.2 & 77.9
& 54.1 & 61.6 & 53.4 & 47.2
& 59.2 & 94.4 \\

+PruneVid \venue{ACL 2025} & 25
& 56.1 & 55.7 & 77.6
& 57.0 & 68.8 & 54.4 & 47.7
& 61.6 & 98.2 \\

+DivPrune \venue{CVPR 2025} & 25
& 54.6 & \underline{56.4} & 77.7
& 57.1 & 69.0 & 54.6 & \underline{47.9}
& 61.5 & 98.0 \\

+FastVID \venue{NeurIPS 2025} & 25
& 56.5 & 56.3 & 77.2
& 57.8 & 70.1 & 55.4 & 47.8
& 62.0 & 98.8 \\

+FLASHVID \venue{ICLR 2026 Oral} & 25
& 56.6 & 56.2 & \underline{78.2}
& \underline{58.4} & 70.5 & 55.7 & \textbf{49.1}
& 62.3 & 99.3 \\

+AOT \venue{CVPR 2026} & 25
& 57.1 & 56.0 & 76.7
& 54.5 & 64.5 & 51.8 & 47.1
& 61.1 & 97.4 \\

+EarlyTom \venue{CVPR 2026} & 25
& \underline{57.4} & 56.3 & 78.1
& \textbf{58.5} & \underline{70.7} & \textbf{56.9} & 47.8
& \underline{62.6} & \underline{99.8} \\

+TimeTD & 25
& \textbf{58.2} & \textbf{57.9} & \textbf{78.8}
& \underline{58.4} & \textbf{71.1} & \underline{56.3} & 47.6
& \textbf{63.3} & \textbf{101.0} \\
\midrule

+FastV \venue{ECCV 2024} & 15
& 53.2 & 54.9 & 77.1
& 54.5 & 65.1 & 53.4 & 45.0
& 60.0 & 95.6 \\

+SparseVLM \venue{ICML 2025} & 15
& 52.8 & 54.2 & 76.6
& 52.8 & 62.6 & 51.1 & 44.6
& 59.1 & 94.3 \\

+VisionZip \venue{CVPR 2025} & 15
& 44.4 & 43.5 & 77.2
& 46.0 & 50.4 & 45.8 & 41.8
& 52.8 & 84.1 \\

+PruneVid \venue{ACL 2025} & 15
& 55.1 & 54.5 & 76.2
& 55.6 & 67.2 & 52.8 & 46.7
& 60.4 & 96.2 \\

+DivPrune \venue{CVPR 2025} & 15
& 55.9 & 55.1 & 76.8
& 56.3 & 66.7 & 54.2 & \underline{48.2}
& 61.0 & 97.3 \\

+FastVID \venue{NeurIPS 2025} & 15
& 56.0 & \underline{56.2} & 77.9
& 56.3 & 68.0 & 54.0 & 47.1
& 61.6 & 98.2 \\

+FLASHVID \venue{ICLR 2026 Oral} & 15
& 56.5 & \underline{56.2} & \textbf{78.1}
& 56.4 & 66.8 & \underline{54.9} & 47.6
& \underline{61.8} & \underline{98.5} \\

+AOT \venue{CVPR 2026} & 15
& 56.5 & 55.1 & 76.2
& 53.9 & 62.7 & 52.1 & 47.0
& 60.4 & 96.3 \\

+EarlyTom \venue{CVPR 2026} & 15
& \textbf{57.5} & 54.4 & 77.9
& \underline{56.9} & \underline{68.1} & 54.4 & 48.0
& 61.7 & 98.4 \\

+TimeTD & 15
& \underline{57.0} & \textbf{56.5} & \underline{78.0}
& \textbf{57.3} & \textbf{68.3} & \textbf{55.1} & \textbf{48.6}
& \textbf{62.2} & \textbf{99.2} \\
\bottomrule
\end{tabular}
\caption{Comparison of token compression methods under different retention ratios on LLaVA-OneVision-Qwen2-7B. Best and second-best results within each retention block are highlighted in bold and underlined. $R$ denotes the token budget.}
\label{tab:main_results}
\end{table*}

\begin{table*}[t]
\centering
\small
\setlength{\tabcolsep}{3.3pt}
\renewcommand{\arraystretch}{1.02}

\begin{tabular}{lc|cccccccc|c}
\toprule
\multirow{2}{*}{\textbf{Method}}
& \multirow{2}{*}{\textbf{$R$ (\%)}}
& \multirow{2}{*}{\textbf{MVBench}}
& \multirow{2}{*}{\textbf{LongVideo}}
& \multirow{2}{*}{\textbf{NextQA}}
& \multicolumn{4}{c}{\textbf{VideoMME}}
& \multirow{2}{*}{\textbf{Avg. Score}}
& \multirow{2}{*}{\textbf{Avg. acc.(\%)}} \\
\cmidrule(lr){6-9}
& & & & &
\textbf{Overall}
& \textbf{Short}
& \textbf{Medium}
& \textbf{Long}
& & \\
\midrule

+Baseline & 100
& 60.4 & 59.6 & 81.2
& 64.1 & 76.9 & 62.0 & 53.4
& 66.3 & 100.0 \\
\midrule

+DyCoke \venue{CVPR 2025} & 32.1
& 59.3 & 57.9 & 78.8
& 61.6 & 74.6 & 59.2 & 51.0
& 64.4 & 97.1 \\

+FastV \venue{ECCV 2024} & 25
& 58.0 & \underline{58.3} & 75.2
& 61.0 & 71.3 & 60.7 & 51.0
& 63.1 & 95.2 \\

+SparseVLM \venue{ICML 2025} & 25
& 56.7 & 58.0 & 74.0
& 60.1 & 71.1 & 59.1 & 50.1
& 62.2 & 93.8 \\

+VisionZip \venue{CVPR 2025} & 25
& 56.4 & 54.1 & 77.9
& 61.0 & 73.4 & 59.6 & 50.0
& 62.4 & 94.0 \\

+DivPrune \venue{CVPR 2025} & 25
& 54.7 & 57.5 & 75.7
& 61.4 & 72.7 & 60.3 & 51.1
& 62.4 & 94.1 \\

+FastVID \venue{NeurIPS 2025} & 25
& 59.3 & \underline{58.3} & 78.1
& \underline{62.6} & \textbf{74.9}
& \underline{60.9} & 52.0
& 64.6 & 97.4 \\

+FLASHVID \venue{ICLR 2026 Oral} & 25
& \underline{60.0} & \underline{58.3}
& \underline{79.0}
& 62.2 & 74.1 & 60.0 & \textbf{52.3}
& \underline{64.9} & \underline{97.8} \\

+AOT \venue{CVPR 2026} & 25
& 58.8 & 56.2 & 76.8
& 58.7 & 69.9 & 56.0 & 50.2
& 62.6 & 94.4 \\

+TimeTD & 25
& \textbf{61.7} & \textbf{59.1}
& \textbf{79.6}
& \textbf{62.7} & \underline{74.7}
& \textbf{61.1} & \underline{52.2}
& \textbf{65.8} & \textbf{99.2} \\
\midrule

+FastV \venue{ECCV 2024} & 15
& 54.3 & 55.0 & 75.3
& 51.3 & 56.4 & 51.1 & 46.2
& 59.0 & 88.9 \\

+SparseVLM \venue{ICML 2025} & 15
& 53.1 & 52.7 & 73.6
& 55.7 & 65.0 & 53.9 & 48.3
& 58.8 & 88.6 \\

+VisionZip \venue{CVPR 2025} & 15
& 56.7 & 54.7 & 77.4
& 60.3 & 70.3 & 58.8 & \underline{51.7}
& 62.3 & 93.9 \\

+FastVID \venue{NeurIPS 2025} & 15
& \underline{58.8} & 56.8 & 77.8
& 61.1 & \underline{73.4} & 58.1
& \textbf{51.8}
& 63.6 & 95.9 \\

+HoliTom \venue{NeurIPS 2025} & 15
& 57.8 & 55.6 & \textbf{78.0}
& 61.0 & \underline{73.4}
& \underline{59.6} & 50.0
& 63.1 & 95.1 \\

+FLASHVID \venue{ICLR 2026 Oral} & 15
& 57.8 & \textbf{57.6} & \underline{77.9}
& \underline{61.5} & \textbf{74.1}
& 59.1 & 51.2
& \underline{63.7} & \underline{96.0} \\

+AOT \venue{CVPR 2026} & 15
& 57.8 & 55.0 & 77.0
& 57.8 & 68.8 & 55.7 & 49.0
& 61.9 & 93.3 \\

+TimeTD & 15
& \textbf{60.3} & \underline{57.4}
& \underline{77.9}
& \textbf{61.6} & 73.2
& \textbf{60.2} & 51.3
& \textbf{64.3} & \textbf{97.0} \\
\bottomrule
\end{tabular}

\caption{
Comparison of token compression methods on
LLaVA-Video-Qwen2-7B.
Best and second-best results among methods with the same
retention ratio are highlighted in bold and underlined.
$R$ denotes the token budget.
}
\label{tab:supp_main_results}
\end{table*}

\noindent\textbf{Reformulating the variational predictive term.} Since the selected and unselected tokens partition the tokens at time $t$, we have $Z_t=R_t\cup S_t$ and
$Z_{<t}=(R_{<t},S_{<t})$. By the chain rule,
\begin{equation}
q(R_t\mid R_{<t},S_{\le t})
q(S_t\mid Z_{<t})
=
q(Z_t\mid Z_{<t}).
\end{equation}
The variational upper bound can therefore be written as
\begin{equation}
    H(R\mid S)
    \le
    \sum_{t=1}^T
    \mathbb E_p\left[
    \log q(S_t\mid Z_{<t})
    -
    \log q(Z_t\mid Z_{<t})
    \right].
\end{equation}
For any observed video, $\log q(Z_t\mid Z_{<t})$ is
independent of the choice of $S$. Thus, minimizing the upper
bound under the frame-wise budget constraint is equivalent to
\begin{equation}
    \min_{S:\,|S_t|=n_t}
    \sum_{t=1}^T
    \mathbb E_p[\log q(S_t\mid Z_{<t})].
\end{equation}

To obtain a tractable token-wise objective, we adopt the
factorization approximation
\begin{equation}
    q(S_t\mid Z_{<t})
    \approx
    \prod_{s\in S_t}q(s\mid Z_{<t}),
\end{equation}
which yields the surrogate objective
\begin{equation}
    \min_{S:\,|S_t|=n_t}
    \sum_{t=1}^T
    \sum_{s\in S_t}
    \mathbb E_p[\log q(s\mid Z_{<t})].
\end{equation}
For each frame, this surrogate is minimized by selecting the
$n_t$ tokens with the smallest predictive log-likelihood. Under
the Gaussian predictive model
$q(s\mid Z_{<t})
=\mathcal N(s;\mu_{t-1},\tilde{\Sigma}_{t-1})$, we have
\begin{equation}
\begin{aligned}
    &\arg\min_{s\in Z_t}\log q(s\mid Z_{<t}) \\
    &\qquad=
    \arg\max_{s\in Z_t}
    (s-\mu_{t-1})^\top
    \tilde{\Sigma}_{t-1}^{-1}
    (s-\mu_{t-1}) \\
    &\qquad=
    \arg\max_{s\in Z_t} d_t(s).
\end{aligned}
\end{equation}
Therefore, selecting the top-$n_t$ tokens with the largest
Mahalanobis distances exactly minimizes the token-wise surrogate,
providing an approximate solution to the original conditional-entropy
objective.

\noindent\textbf{Interpretation as history-relative diversity.}
A small Mahalanobis distance indicates that a token is well explained
by the historical distribution and carries limited incremental
information. Conversely, a large distance identifies content that is
unlikely under the accumulated history. The proposed criterion
therefore favors history-relative novelty and improves the temporal
coverage of the retained tokens.

\noindent\textbf{Relation to mutual information.}
When the retained and discarded token sequences form an
order-preserving partition of the full sequence, i.e.,
$Z=(S,R)$, we have
\begin{equation}
    I(S;Z)
    =
    H(Z)-H(Z\mid S)
    =
    H(Z)-H(R\mid S).
\end{equation}
Since the distribution of $Z$ is independent of the selection rule,
minimizing $H(R\mid S)$ is equivalent to maximizing the mutual
information between the retained tokens and the full token sequence.

\section{Experiments}
In this section, we conduct extensive experiments across multiple benchmarks and Video-LLMs to comprehensively evaluate the proposed method. We first describe the experimental settings in Sec.~4.1, then present the main experimental results in Sec.~4.2, followed by ablation studies and efficiency analysis in Sec.~4.3, and finally present case studies in Sec.~4.4.

\subsection{Experimental Settings}
\noindent\textbf{Benchmarks.}
We evaluate TimeTD on four widely used benchmarks covering long-context
understanding, fine-grained temporal reasoning, causal question answering,
and videos of varying durations:
LongVideoBench~\cite{wu2024longvideobench},
MVBench~\cite{li2024mvbench},
NExT-QA~\cite{xiao2021next}, and
Video-MME~\cite{fu2025video}.

\noindent\textbf{Compared baselines.}
We compare TimeTD with representative training-free visual token
compression methods, including
DyCoke~\cite{tao2025dycoke},
FastV~\cite{chen2024image},
VisionZip~\cite{yang2025visionzip},
FastVID~\cite{shenfastvid},
SparseVLM~\cite{zhang2025sparsevlm},
DivPrune~\cite{alvar2025divprune},
FLASHVID~\cite{fanflashvid},
HoliTom~\cite{shaoholitom},
PruneVid~\cite{huang2025prunevid},
AOT~\cite{aot}, and
EarlyTom~\cite{earlytom}.
Together, these baselines cover major training-free compression
paradigms, including attention- or text-guided pruning,
diversity-based token selection, dynamic token allocation,
spatiotemporal merging and aggregation, and compression at different
stages of the Video-LLM inference pipeline.

\noindent\textbf{Implementation details.}
We evaluate our method on representative Video-LLMs, including \textbf{LLaVA-OneVision}~\cite{lillava} and \textbf{LLaVA-Video}~\cite{zhangllava}, to verify its generality across different model architectures, following their official frame-sampling and visual-tokenization configurations. Unless otherwise specified, we use the same TimeTD configuration across all experiments and compare all methods under matched token budgets. We report the standard metric for each benchmark and the performance retention ratio, defined as the compressed-model performance relative to the corresponding uncompressed baseline.

\subsection{Main Results}

\begin{table}[t]

\centering
\small
\setlength{\tabcolsep}{6pt}
\renewcommand{\arraystretch}{1.02}
\begin{tabular}{lcccc}
\toprule
\textbf{Method} & \textbf{Overall} & \textbf{Short} & \textbf{Medium} & \textbf{Long} \\
\midrule
Baseline      & 58.6 & 70.3 & 56.6 & 48.8 \\
Ours          & \textbf{58.4} & \textbf{71.1} & \textbf{56.3} & \textbf{47.6} \\
w/o dynamic allocate  & 57.2 & 69.2 & 54.7 & 47.5 \\
w/o maha novelty   & 57.1 & 68.9 & 55.4 & 46.8 \\
Random        & 56.5 & 68.6 & 54.1 & 46.9 \\
\bottomrule
\end{tabular}
\caption{Ablation of TimeTD components on Video-MME using LLaVA-OneVision at a $25\%$ token budget.}
\label{tab:ablation_components}
\end{table}

As shown in Tables~\ref{tab:main_results} and
\ref{tab:supp_main_results}, TimeTD achieves the best average
performance among compressed methods across both backbones and
retention ratios. On LLaVA-OneVision, TimeTD obtains average scores
of \textbf{63.3} and \textbf{62.2} with only 25\% and 15\% of the
visual tokens, corresponding to \textbf{101.0\%} and \textbf{99.2\%}
performance retention, respectively. These results outperform the
strongest competing compression method by 0.7 and 0.4 points under
the two budgets. On LLaVA-Video, TimeTD achieves average scores of
\textbf{65.8} and \textbf{64.3}, retaining \textbf{99.2\%} and
\textbf{97.0\%} of the full-token performance and surpassing the
strongest compressed baselines by 0.9 and 0.6 points, respectively.
Particularly, TimeTD performs strongly on MVBench and
LongVideoBench, achieving the best or near-best compressed results
in most settings and indicating strong performance in temporally
demanding and long-context video understanding.

\subsection{Ablation And Analysis}

\begin{figure}[t]
  \centering
  \includegraphics[width=\columnwidth]{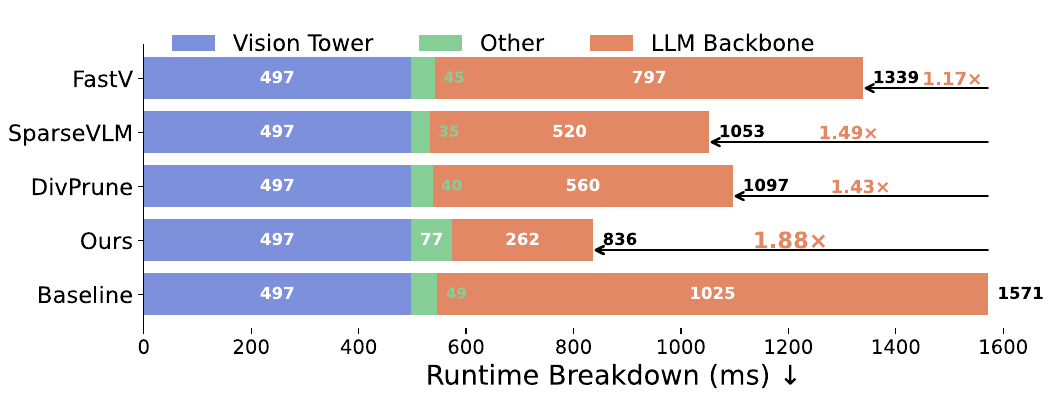}

  \caption{Inference runtime breakdown. TimeTD compresses visual tokens before the LLM. }
  \label{fig:runtime_breakdown}
  
\end{figure}

\textbf{Component ablation.}
As shown in Table~\ref{tab:ablation_components}, removing either dynamic budget allocation or temporal novelty degrades performance across all Video-MME splits, while random selection yields the lowest overall score, demonstrating that the two components are complementary and both contribute to effective token compression.

\noindent\textbf{Effect of novelty metric.}
As shown in Table~\ref{tab:ablation_novelty}, Mahalanobis distance outperforms cosine similarity, L2 distance, and random selection, demonstrating the benefit of covariance-aware novelty estimation for video token selection.

\begin{table}[t]

\centering
\small
\setlength{\tabcolsep}{6pt}
\renewcommand{\arraystretch}{1.02}
\begin{tabular}{lcccc}
\toprule
\textbf{Method} & \textbf{Overall} & \textbf{Short} & \textbf{Medium} & \textbf{Long} \\
\midrule
Baseline              & 58.6 & 70.3 & 56.6 & 48.8 \\
+Mahalanobis (Ours)   & \textbf{58.4} & \textbf{71.1} & \textbf{56.3} & \textbf{47.6} \\
+Random               & 57.1 & 68.9 & 55.4 & 46.8 \\
+Cosine               & 57.1 & 68.7 & 54.6 & 48.3 \\
+L2                   & 57.3 & 68.9 & 55.8 & 47.3 \\
\bottomrule
\end{tabular}
\caption{Ablation of token novelty scoring strategies on Video-MME at a $25\%$ token budget.}
\label{tab:ablation_novelty}
\end{table}

\begin{table}[t]
\centering
\small
\setlength{\tabcolsep}{10.2pt}
\renewcommand{\arraystretch}{1.15}
\begin{tabular}{@{}lccc@{}}
\toprule
\textbf{Selection}
& \shortstack{\textbf{Downstream}\\\textbf{Importance}}
& \shortstack{\textbf{Attention}\\\textbf{Contribution}}
& \shortstack{\textbf{Question}\\\textbf{Relevance}} \\
\midrule
Random
& 0.003 & 0.27 & 0.26 \\

TimeTD
& \textbf{0.051} & \textbf{0.48} & \textbf{0.42} \\
\bottomrule
\end{tabular}
\caption{Downstream relevance of retained tokens at a $25\%$ token budget.
The metrics evaluate answer-probability impact and overlap with
attention and question relevant tokens.}
\label{tab:downstream_relevance}
\end{table}

\begin{table*}[t]
\centering
\small
\setlength{\tabcolsep}{6.8pt}
\renewcommand{\arraystretch}{1.08}
\begin{tabular}{llrrrrrrr}
\toprule
\textbf{Model}
& \textbf{Method}
& \textbf{R (\%)}
& \textbf{Tokens}
& \textbf{TFLOPs}
& \textbf{LLM (s)}
& \textbf{KV Cache (GB)}
& \textbf{Maha. (s)}
& \textbf{Avg.} \\
\midrule

\multirow{3}{*}{OV}
& Base
& 100
& 6272
& 40.8
& 0.95
& 0.295
& --
& 62.7 \\

& TimeTD
& 25
& 1568 {\scriptsize ($-75.0\%$)}
& 8.7 {\scriptsize ($-78.7\%$)}
& 0.25 {\scriptsize ($-74.1\%$)}
& 0.078 {\scriptsize ($-73.4\%$)}
& 0.00183
& 63.3 {\scriptsize ($+0.6$)} \\

& TimeTD
& 15
& 941 {\scriptsize ($-85.0\%$)}
& 5.1 {\scriptsize ($-87.5\%$)}
& 0.17 {\scriptsize ($-82.6\%$)}
& 0.049 {\scriptsize ($-83.2\%$)}
& 0.00188
& 62.2 {\scriptsize ($-0.5$)} \\

\midrule

\multirow{3}{*}{LV}
& Base
& 100
& 10816
& 80.2
& 1.99
& 0.584
& --
& 66.3 \\

& TimeTD
& 25
& 2704 {\scriptsize ($-75.0\%$)}
& 15.6 {\scriptsize ($-80.5\%$)}
& 0.47 {\scriptsize ($-76.1\%$)}
& 0.151 {\scriptsize ($-74.2\%$)}
& 0.00360
& 65.8 {\scriptsize ($-0.5$)} \\

& TimeTD
& 15
& 1622 {\scriptsize ($-85.0\%$)}
& 9.0 {\scriptsize ($-88.8\%$)}
& 0.31 {\scriptsize ($-84.6\%$)}
& 0.093 {\scriptsize ($-84.1\%$)}
& 0.00368
& 64.3 {\scriptsize ($-2.0$)} \\

\bottomrule
\end{tabular}
\caption{
Accuracy and efficiency of TimeTD on LLaVA-OneVision (OV) and LLaVA-Video (LV). LLM inference and Mahalanobis-distance latencies, along with peak KV-cache usage, are measured with batch size 1. Parentheses indicate reductions from the full-token baseline, except for Avg., where they denote absolute accuracy changes.
}
\label{tab:tradeoff_profile}
\end{table*}

\begin{table}[t]
\centering
\small
\setlength{\tabcolsep}{2.2pt}
\renewcommand{\arraystretch}{1.02}
\begin{tabular*}{\columnwidth}{
@{\extracolsep{\fill}}llcccc@{}
}
\toprule
\textbf{Component}
& \textbf{Variant}
& \textbf{MVB}
& \textbf{LongV}
& \textbf{V-MME}
& \textbf{Lat. (s)} \\
\midrule

\multirow{3}{*}{Covariance}
& Full
& 58.6 & 58.8 & 59.0 & 127.30 \\
& Shrinkage
& 58.5 & 57.1 & 56.8 & 39.29 \\
& Low-rank
& 58.5 & 57.4 & 56.9 & 2.11 \\
\cmidrule(lr){1-6}

History update
& Pre-frame
& 57.8 & 56.6 & 56.6 & 0.55 \\
\cmidrule(lr){1-6}

First frame
& Diversity
& 57.9 & 57.0 & 56.7 & 0.65 \\
\cmidrule(lr){1-6}

\textbf{Default}
& \textbf{TimeTD}
& \textbf{58.2}
& \textbf{57.9}
& \textbf{58.4}
& \textbf{0.59} \\

\bottomrule
\end{tabular*}
\caption{
Ablation of covariance modeling, history updating, and first-frame selection. Latency is measured per sample.
}
\label{tab:design_ablation}
\end{table}

\begin{figure}[t]
    \centering
    \includegraphics[width=0.98\linewidth]{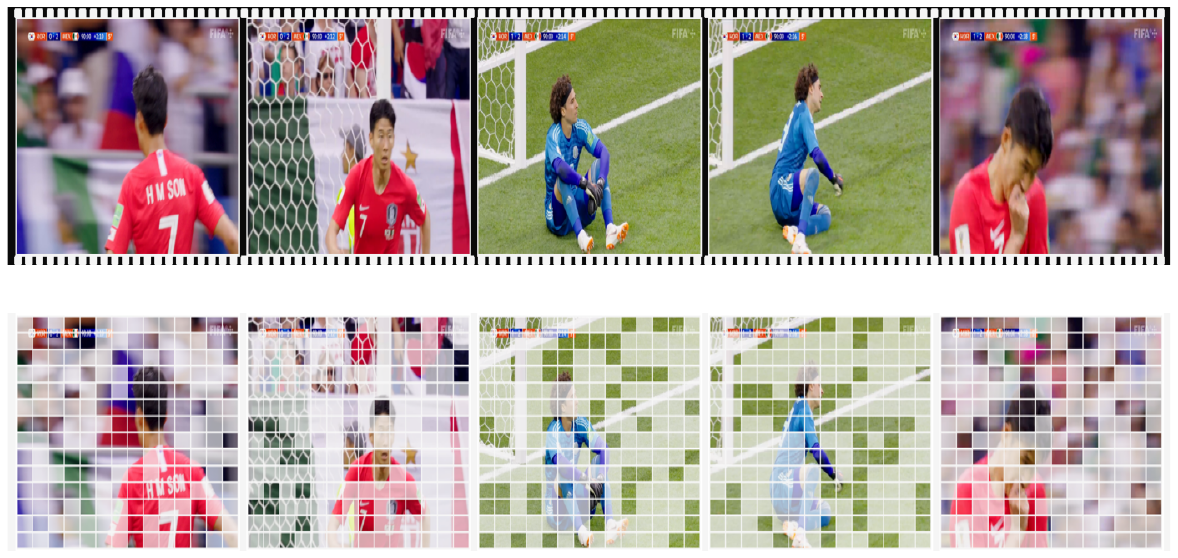}
    \caption{Visualization of TimeTD behaviors.}
    \label{fig:case study}
   
\end{figure}

\noindent\textbf{Downstream relevance of selected tokens.}
We evaluate whether the retained tokens contribute to downstream
prediction using three metrics,as shown in Table~\ref{tab:downstream_relevance}. Let $S$ denote the selected token set
and $R$ a randomly sampled set of the same size. \emph{Downstream
Importance} measures the average decrease in the ground-truth answer
probability when $S$ is replaced by $R$. \emph{Attention Contribution}
computes the overlap between $S$ and the top-$k$ visual tokens receiving
the highest attention during answer generation. \emph{Query Relevance}
computes the overlap between $S$ and the top-$k$ visual tokens ranked
by aggregated text-to-visual attention across the LLM layers. For both
overlap metrics, $k=|S|$.

\noindent\textbf{Design ablations.}
Table~\ref{tab:design_ablation} evaluates covariance
models, history-update strategies, and first-frame selection criteria.
Full covariance slightly improves accuracy metrics but
increases latency to 127.30 seconds per sample, while low-rank and
shrinkage approximations yield less favorable accuracy--efficiency
trade-offs. Using all preceding-frame tokens to construct the historical
distribution outperforms relying only on the latest frame,
providing a more complete reference for history-relative
novelty estimation. Saliency-based first-frame selection is
also more effective than the diversity-based alternative.
We therefore adopt unregularized diagonal covariance,
full-history updating, and saliency-based first-frame
selection, which process each sample in 0.59 seconds.

\noindent\textbf{Efficiency Analysis.}
Table~\ref{tab:tradeoff_profile} shows that TimeTD substantially
reduces computation, LLM latency, and KV-cache usage on both backbones.
At a $25\%$ token budget, it reduces LLM latency by
$74.1\%$/$76.1\%$ and KV-cache usage by $73.4\%$/$74.2\%$ on
LLaVA-OneVision/LLaVA-Video, while maintaining near-baseline accuracy.
At $15\%$, both reductions exceed $82\%$.The corresponding TFLOPs are reduced by $78.7\%$/$80.5\%$ at the
$25\%$ budget and by $87.5\%$/$88.8\%$ at the $15\%$ budget.
The small Mahalanobis overhead is therefore substantially outweighed
by the reduction in downstream LLM computation. Mahalanobis scoring requires
only $1.83$--$3.68$ ms per sample, and
Figure~\ref{fig:runtime_breakdown} reports a
\textbf{1.88$\times$} speedup.

\subsection{Case Study}


We further analyze the token retention behavior of TimeTD through qualitative case studies. As shown in Fig.~\ref{fig:case study}, the retained-token
locations vary across consecutive frames rather than remaining fixed.
Regions with relatively stable or repeated visual content tend to be
selected less frequently, whereas the selected locations shift toward
regions where objects, poses, or scene content change over time. The
number and spatial distribution of retained tokens also differ across
frames, reflecting the frame-adaptive allocation and history-relative
selection process shown in the visualization. More qualitative examples
are provided in Appendix~B.

\section{Conclusion}

In this paper, we propose a training-free video token compression method for Video-LLMs that explicitly models temporal novelty with respect to historical context. Our method combines dynamic frame-wise token budget allocation with temporal Mahalanobis novelty-based token selection, enabling the model to preserve more informative visual tokens while removing redundant content under constrained token budgets. Extensive experiments on multiple Video-LLMs and benchmarks demonstrate that the proposed method achieves a strong trade-off between efficiency and performance. In particular, our method consistently maintains competitive accuracy under aggressive compression ratios, and yields favorable gains in long-video understanding and practical inference efficiency.
We hope this work can provide a useful step toward more temporally aware and scalable video token compression for efficient Video-LLM inference.



\bibliography{aaai2027}

\clearpage
\appendix
\section{Datasets}
\label{app:datasets}

\begin{figure*}[t]
    \centering
    \includegraphics[width=0.98\linewidth]
    {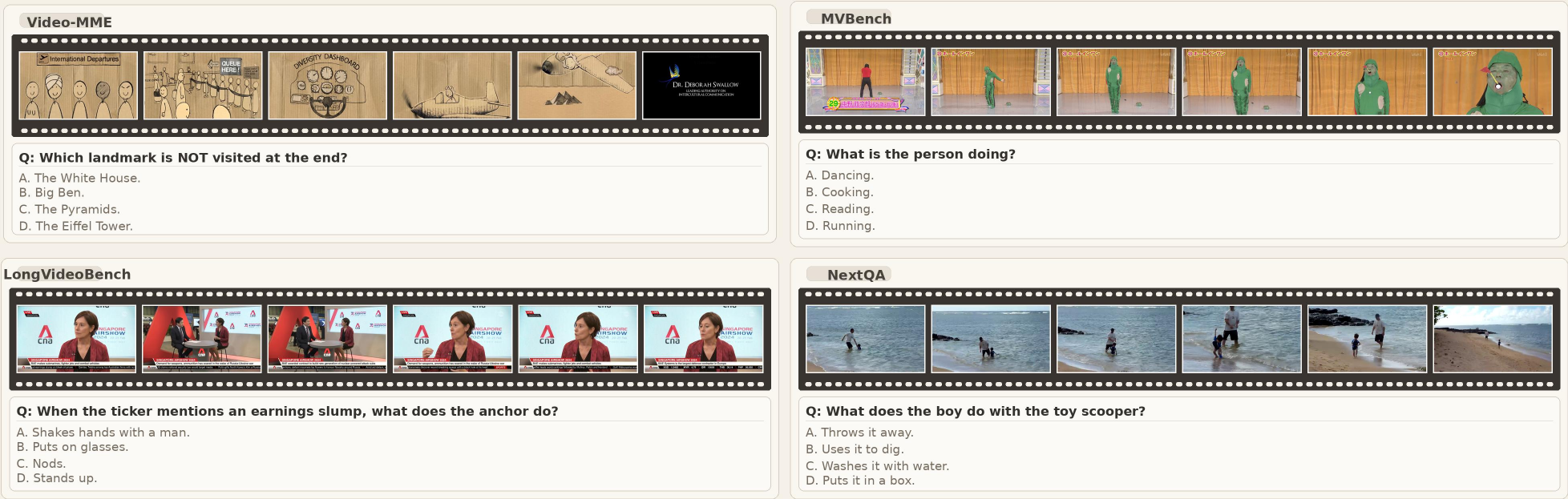}
    \caption{
        Representative examples from the four evaluation benchmarks:
        Video-MME, MVBench, LongVideoBench, and NExT-QA. Each example
        contains sampled video frames and the corresponding
        multiple-choice question.
    }
    \label{fig:benchmark}
\end{figure*}

We evaluate TimeTD on four widely used video-understanding benchmarks
covering short-video reasoning, long-video understanding, and
fine-grained temporal comprehension. Representative examples are shown
in Figure~\ref{fig:benchmark}.

\noindent\textbf{Video-MME}~\cite{fu2025video}.
Video-MME is a comprehensive benchmark for evaluating the video
understanding capabilities of multimodal large language models. It
contains 900 manually curated videos with a total duration of
approximately 254 hours and 2,700 human-annotated multiple-choice
question--answer pairs. The benchmark covers six primary visual domains
and 30 fine-grained subcategories. It includes short-, medium-, and
long-duration videos ranging from 11 seconds to one hour, supporting
evaluation of both general video understanding and long-context temporal
reasoning.

\noindent\textbf{LongVideoBench}~\cite{wu2024longvideobench}.
LongVideoBench evaluates long-context interleaved video--language
understanding. It contains 3,763 videos and 6,678 human-annotated
multiple-choice question--answer pairs. Its questions span 17
fine-grained categories and require models to retrieve relevant evidence
from long multimodal contexts and reason over the referred content.

\noindent\textbf{NExT-QA}~\cite{xiao2021next}.
NExT-QA focuses on explanatory video question answering. It contains
5,440 videos and approximately 52K manually annotated question--answer
pairs. Its causal, temporal, and descriptive questions evaluate event
causality, temporal action understanding, and object interactions in
dynamic scenes.

\noindent\textbf{MVBench}~\cite{li2024mvbench}.
MVBench is a comprehensive benchmark for temporal video understanding.
It consists of 20 multiple-choice tasks requiring dynamic analysis
beyond single-frame recognition. Each task contains 200 question--answer
pairs and covers a distinct aspect of temporal perception or reasoning.

\begin{figure*}[t]
    \centering
    \includegraphics[width=0.98\linewidth]
    {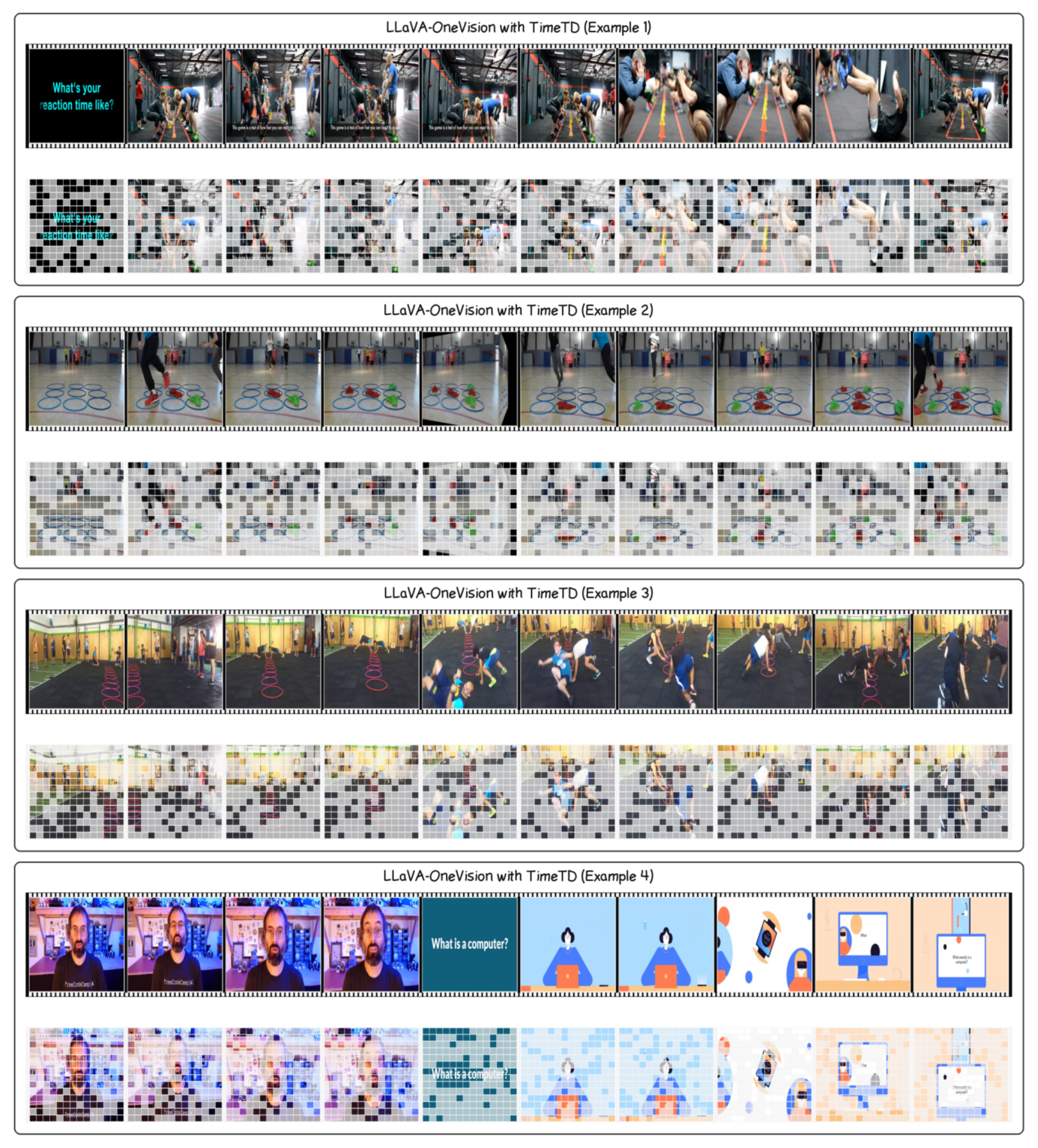}
    \caption{
        Qualitative visualization of TimeTD on LLaVA-OneVision.
        The top row shows the input frames, and the bottom row shows
        the corresponding patch-level selection patterns. TimeTD
        preserves temporally novel regions relative to the historical
        context while progressively filtering repeated visual content.
    }
    \label{fig:case_studies}
\end{figure*}

\section{Additional Qualitative Results}
\label{app:qualitative}

We provide additional qualitative results to examine the temporal
behavior of TimeTD. As shown in Figure~\ref{fig:case_studies}, the
selected patches change with the video content over time. Repeated
content is progressively filtered, whereas newly emerging visual
evidence is more likely to be retained. This behavior is consistent
with the proposed temporal novelty modeling.

\subsection{Additional Benchmark Results}

To further evaluate the generalization ability of TimeTD, we conduct additional experiments on MLVU and TempCompass under the 25\% token retention setting. As shown in Table~\ref{tab:additional_benchmarks}, TimeTD achieves competitive performance across both benchmarks, demonstrating its effectiveness on diverse long-video understanding scenarios.

\section{Implementation Details}
\label{app:implementation}

We conduct all experiments on NVIDIA L20 GPUs. We evaluate TimeTD on
two representative Video-LLM backbones:
LLaVA-Video-Qwen2-7B~\cite{zhangllava} and
LLaVA-OneVision-Qwen2-7B~\cite{lillava}. Unless otherwise specified,
all experimental settings follow the official configurations of the
corresponding models.

\begin{table}[t]
\centering
\small
\setlength{\tabcolsep}{2.5pt}
\renewcommand{\arraystretch}{1.05}
\begin{tabular}{@{}lcccccc@{}}
\toprule
\multirow{2}{*}{\textbf{Benchmark}}
& \multicolumn{1}{c}{\textbf{Full Token}}
& \multicolumn{5}{c}{\textbf{25\% Token Budget}} \\
\cmidrule(lr){2-2}
\cmidrule(lr){3-7}
&
\shortstack{\textbf{LLaVA-}\\\textbf{OV}}
& \textbf{FastV}
& \shortstack{\textbf{Vision}\\\textbf{Zip}}
& \shortstack{\textbf{Sparse}\\\textbf{VLM}}
& \shortstack{\textbf{Fast}\\\textbf{VID}}
& \textbf{Ours} \\
\midrule

MLVU
& 63.0
& 59.6
& 58.5
& 60.7
& \underline{64.1}
& \textbf{64.4} \\

TempCompass
& 64.5
& 62.3
& 63.4
& 63.6
& \underline{63.8}
& \textbf{64.0} \\

\bottomrule
\end{tabular}
\caption{
Additional results on MLVU and TempCompass. LLaVA-OneVision uses the
full visual-token sequence, while all compression methods retain
$25\%$ of the visual tokens. Bold and underlined values denote the
best and second-best compressed results, respectively.
}
\label{tab:additional_benchmarks}
\end{table}

\begin{itemize}

    \item \textbf{FastV}~\cite{chen2024image}
    \textbf{(ECCV 2024).}
    FastV is an inner-LLM pruning method that estimates visual-token
    importance in early layers and prunes visual tokens in subsequent
    layers. We follow its original settings and evaluate
    $R\in\{25\%,15\%\}$ on both backbones. Results are reported in
    Tables~\ref{tab:main_results} and
    \ref{tab:supp_main_results} of the main paper.

    \item \textbf{SparseVLM}~\cite{zhang2025sparsevlm}
    \textbf{(ICML 2025).}
    SparseVLM progressively removes visual tokens using text-guided
    importance estimates derived from self-attention, together with
    layer-wise sparsification and token recycling. We evaluate
    $R\in\{25\%,15\%\}$ on both backbones. Results are reported in
    Tables~\ref{tab:main_results} and
    \ref{tab:supp_main_results} of the main paper.

    \item \textbf{VisionZip}~\cite{yang2025visionzip}
    \textbf{(CVPR 2025).}
    VisionZip originally prunes visual tokens directly from the vision
    encoder outputs. Following the Video-LLM implementation
    in~\cite{shaoholitom}, we apply pruning after visual-token pooling.
    We evaluate $R\in\{25\%,15\%\}$ on both backbones. Results are
    reported in Tables~\ref{tab:main_results} and
    \ref{tab:supp_main_results} of the main paper.

    \item \textbf{PruneVid}~\cite{huang2025prunevid}
    \textbf{(ACL 2025).}
    PruneVid first merges spatially and temporally redundant tokens and
    subsequently compresses the KV cache during decoding according to
    question relevance. We follow its default settings and evaluate
    $R\in\{25\%,15\%\}$ on LLaVA-OneVision. Results are reported in
    Table~\ref{tab:main_results} of the main paper.

    \item \textbf{DivPrune}~\cite{alvar2025divprune}
    \textbf{(CVPR 2025).}
    DivPrune performs visual-token pruning by retaining a diverse token
    subset. We follow its default settings and extend it to Video-LLMs.
    We evaluate $R\in\{25\%,15\%\}$ on LLaVA-OneVision and $R=25\%$
    on LLaVA-Video. Results are reported in
    Tables~\ref{tab:main_results} and
    \ref{tab:supp_main_results} of the main paper.

    \item \textbf{FastVID}~\cite{shenfastvid}
    \textbf{(NeurIPS 2025).}
    FastVID performs visual-token compression using a spatiotemporal
    DPC-kNN pipeline. It first conducts dynamic video segmentation based
    on transition similarity, selects salient tokens using [CLS]
    attention, and removes spatiotemporally redundant tokens through
    DPC-kNN compression. We evaluate $R\in\{25\%,15\%\}$ on both
    backbones. Results are reported in
    Tables~\ref{tab:main_results} and
    \ref{tab:supp_main_results} of the main paper.

    \item \textbf{DyCoke}~\cite{tao2025dycoke}
    \textbf{(CVPR 2025).}
    DyCoke first merges temporally redundant tokens across frames and
    then dynamically prunes less useful visual tokens from the KV cache
    during decoding. Following its method-specific setting, we evaluate
    DyCoke on both backbones at $R=32.1\%$. Results are reported in
    Tables~\ref{tab:main_results} and
    \ref{tab:supp_main_results} of the main paper.

    \item \textbf{HoliTom}~\cite{shaoholitom}
    \textbf{(NeurIPS 2025).}
    HoliTom combines temporal segmentation and spatiotemporal merging
    before the LLM with similarity-based token merging inside the LLM.
    We evaluate HoliTom on LLaVA-Video with a pre-LLM retention ratio
    of $R=15\%$. Results are reported in
    Table~\ref{tab:supp_main_results} of the main paper.

    \item \textbf{FLASHVID}~\cite{fanflashvid}
    \textbf{(ICLR 2026 Oral).}
    FLASHVID combines attention- and diversity-based token selection
    with tree-based spatiotemporal merging before the LLM and performs
    additional attention-based pruning inside the LLM. We evaluate
    $R\in\{15\%,25\%\}$ on both backbones. Results are reported in
    Tables~\ref{tab:main_results} and
    \ref{tab:supp_main_results} of the main paper.

    \item \textbf{AOT}~\cite{aot}
    \textbf{(CVPR 2026 ).} AOT builds attention-guided token anchors and transfers
information from redundant tokens to these anchors using local--global
optimal transport. At the intra-frame level, local- and global-aware
anchors absorb informative features from tokens selected for removal.
At the inter-frame level, AOT partitions the video into temporal clips
and employs keyframe anchors to consolidate similar content across
neighboring frames, while preserving distinctive tokens that capture
temporal variations.

    \item \textbf{EarlyTom}~\cite{earlytom}\textbf{(CVPR 2026 ).}EarlyTom reduces the computational cost of the vision
encoder by compressing visual tokens during intermediate encoding
stages, instead of applying compression only after feature extraction
is completed. It combines an early token reduction mechanism with a
decoupled spatial token selection strategy, thereby shortening the token
sequence processed by the remaining vision-encoder layers. As a result,
it lowers both the visual encoding overhead and the number of visual
tokens delivered to the LLM.

\end{itemize}


\end{document}


\maketitle
\appendix

\setcounter{figure}{0}
\setcounter{table}{0}
\setcounter{equation}{0}
\renewcommand{\thefigure}{S\arabic{figure}}
\renewcommand{\thetable}{S\arabic{table}}
\renewcommand{\theequation}{S\arabic{equation}}

\section{Datasets}
\label{app:datasets}

We evaluate TimeTD on four widely used video-understanding benchmarks
covering short-video reasoning, long-video understanding, and
fine-grained temporal comprehension. Representative examples are shown
in Figure~\ref{fig:benchmark}.

\noindent\textbf{Video-MME}~\cite{fu2025video}.
Video-MME is a comprehensive benchmark for evaluating the video
understanding capabilities of multimodal large language models. It
contains 900 manually curated videos with a total duration of
approximately 254 hours and 2,700 human-annotated multiple-choice
question--answer pairs. The benchmark covers six primary visual domains
and 30 fine-grained subcategories. It includes short-, medium-, and
long-duration videos ranging from 11 seconds to one hour, supporting
evaluation of both general video understanding and long-context temporal
reasoning.

\noindent\textbf{LongVideoBench}~\cite{wu2024longvideobench}.
LongVideoBench evaluates long-context interleaved video--language
understanding. It contains 3,763 videos and 6,678 human-annotated
multiple-choice question--answer pairs. Its questions span 17
fine-grained categories and require models to retrieve relevant evidence
from long multimodal contexts and reason over the referred content.

\noindent\textbf{NExT-QA}~\cite{xiao2021next}.
NExT-QA focuses on explanatory video question answering. It contains
5,440 videos and approximately 52K manually annotated question--answer
pairs. Its causal, temporal, and descriptive questions evaluate event
causality, temporal action understanding, and object interactions in
dynamic scenes.

\noindent\textbf{MVBench}~\cite{li2024mvbench}.
MVBench is a comprehensive benchmark for temporal video understanding.
It consists of 20 multiple-choice tasks requiring dynamic analysis
beyond single-frame recognition. Each task contains 200 question--answer
pairs and covers a distinct aspect of temporal perception or reasoning.

\begin{figure*}[t]
    \centering
    \includegraphics[width=0.98\linewidth]
    {Figures/benchmark_filmstrip_light_bg (1).pdf}
    \caption{
        Representative examples from the four evaluation benchmarks:
        Video-MME, MVBench, LongVideoBench, and NExT-QA. Each example
        contains sampled video frames and the corresponding
        multiple-choice question.
    }
    \label{fig:benchmark}
\end{figure*}

\section{Additional Qualitative Results}
\label{app:qualitative}

\begin{figure*}[t]
    \centering
    \includegraphics[width=0.98\linewidth]
    {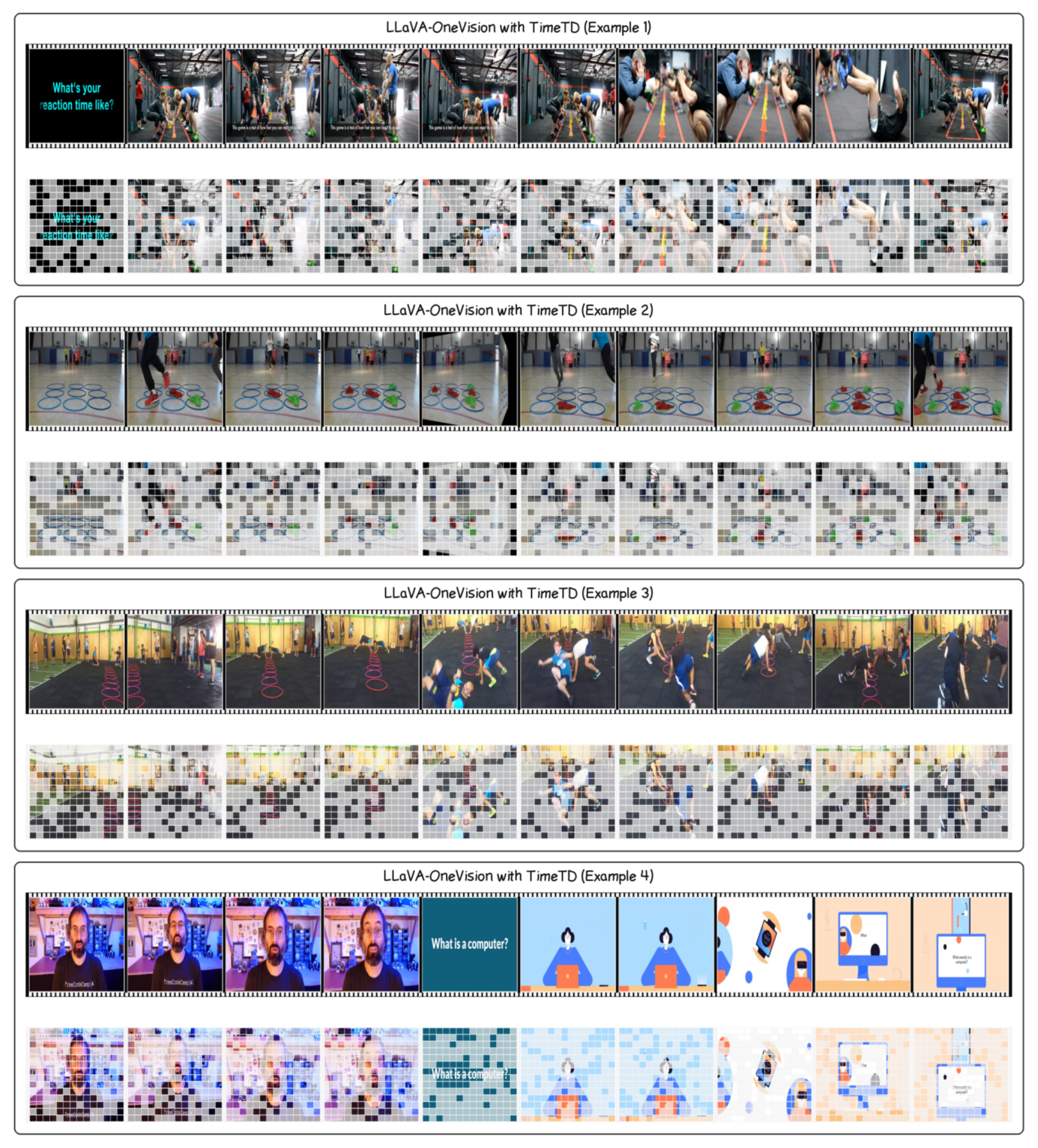}
    \caption{
        Qualitative visualization of TimeTD on LLaVA-OneVision.
        The top row shows the input frames, and the bottom row shows
        the corresponding patch-level selection patterns. TimeTD
        preserves temporally novel regions relative to the historical
        context while progressively filtering repeated visual content.
    }
    \label{fig:case_studies}
\end{figure*}

We provide additional qualitative results to examine the temporal
behavior of TimeTD. As shown in Figure~\ref{fig:case_studies}, the
selected patches change with the video content over time. Repeated
content is progressively filtered, whereas newly emerging visual
evidence is more likely to be retained. This behavior is consistent
with the proposed temporal novelty modeling.

\begin{figure*}[t]
    \centering
    \includegraphics[width=0.98\linewidth]
    {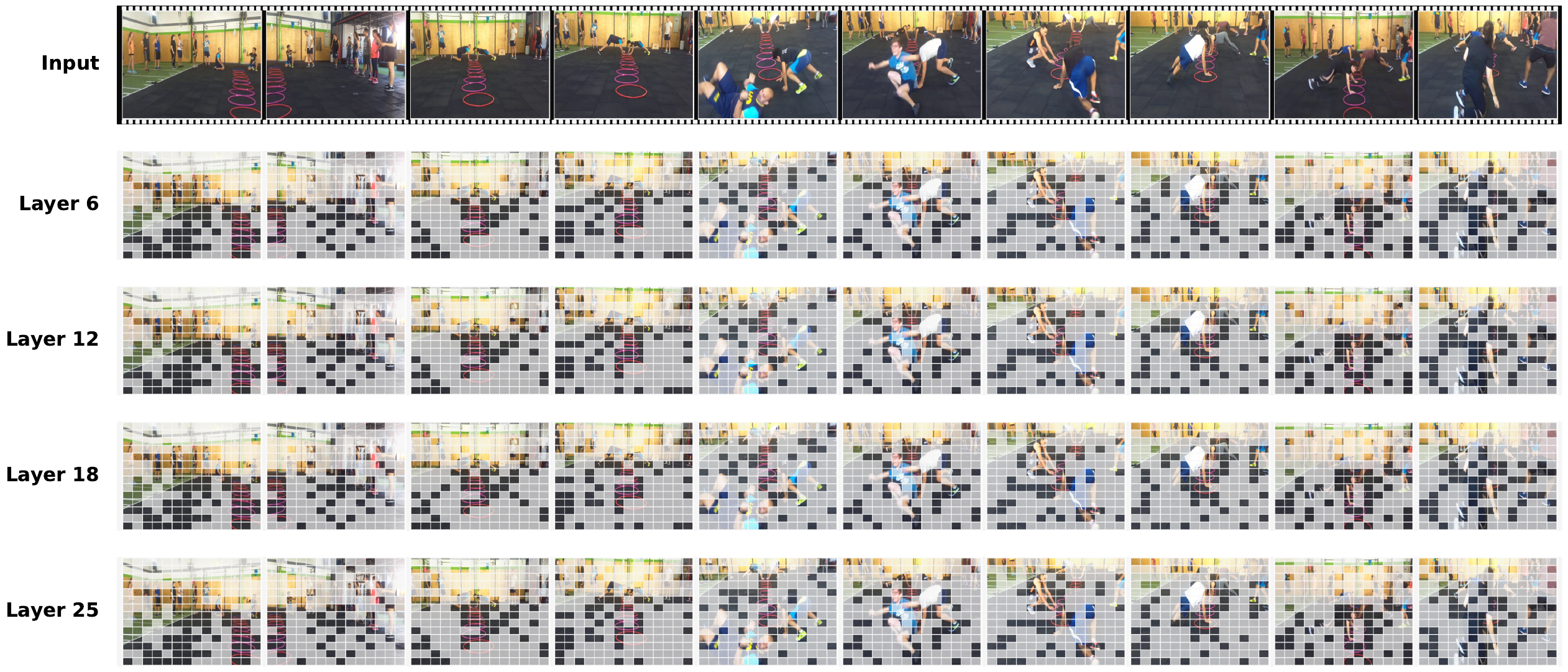}
    \caption{
        Layer-wise visualization of token-selection patterns from
        different SigLIP layers. The first row shows the input video
        frames, and the subsequent rows show patch-level token masks
        obtained from different feature layers.
    }
    \label{fig:siglip_ablation}
\end{figure*}

We further visualize token-selection patterns obtained from different
SigLIP layers. As shown in Figure~\ref{fig:siglip_ablation}, a
considerable portion of the selected tokens is shared across layers,
while noticeable differences remain in local regions. Token selection
is therefore broadly consistent across layers but remains sensitive to
the visual feature level, which helps explain the differences observed
in the layer ablation.

\section{Implementation Details}
\label{app:implementation}

We conduct all experiments on NVIDIA L20 GPUs. We evaluate TimeTD on
two representative Video-LLM backbones:
LLaVA-Video-Qwen2-7B~\cite{zhangllava} and
LLaVA-OneVision-Qwen2-7B~\cite{lillava}. Unless otherwise specified,
all experimental settings follow the official configurations of the
corresponding models.

\begin{itemize}

    \item \textbf{FastV}~\cite{chen2024image}
    \textbf{(ECCV 2024).}
    FastV is an inner-LLM pruning method that estimates visual-token
    importance in early layers and prunes visual tokens in subsequent
    layers. We follow its original settings and evaluate
    $R\in\{25\%,15\%\}$ on both backbones. Results are reported in
    Tables~\ref{main-tab:main_results} and
    \ref{main-tab:supp_main_results} of the main paper.

    \item \textbf{SparseVLM}~\cite{zhang2025sparsevlm}
    \textbf{(ICML 2025).}
    SparseVLM progressively removes visual tokens using text-guided
    importance estimates derived from self-attention, together with
    layer-wise sparsification and token recycling. We evaluate
    $R\in\{25\%,15\%\}$ on both backbones. Results are reported in
    Tables~\ref{main-tab:main_results} and
    \ref{main-tab:supp_main_results} of the main paper.

    \item \textbf{VisionZip}~\cite{yang2025visionzip}
    \textbf{(CVPR 2025).}
    VisionZip originally prunes visual tokens directly from the vision
    encoder outputs. Following the Video-LLM implementation
    in~\cite{shaoholitom}, we apply pruning after visual-token pooling.
    We evaluate $R\in\{25\%,15\%\}$ on both backbones. Results are
    reported in Tables~\ref{main-tab:main_results} and
    \ref{main-tab:supp_main_results} of the main paper.

    \item \textbf{PruneVid}~\cite{huang2025prunevid}
    \textbf{(ACL 2025).}
    PruneVid first merges spatially and temporally redundant tokens and
    subsequently compresses the KV cache during decoding according to
    question relevance. We follow its default settings and evaluate
    $R\in\{25\%,15\%\}$ on LLaVA-OneVision. Results are reported in
    Table~\ref{main-tab:main_results} of the main paper.

    \item \textbf{DivPrune}~\cite{alvar2025divprune}
    \textbf{(CVPR 2025).}
    DivPrune performs visual-token pruning by retaining a diverse token
    subset. We follow its default settings and extend it to Video-LLMs.
    We evaluate $R\in\{25\%,15\%\}$ on LLaVA-OneVision and $R=25\%$
    on LLaVA-Video. Results are reported in
    Tables~\ref{main-tab:main_results} and
    \ref{main-tab:supp_main_results} of the main paper.

    \item \textbf{FastVID}~\cite{shenfastvid}
    \textbf{(NeurIPS 2025).}
    FastVID performs visual-token compression using a spatiotemporal
    DPC-kNN pipeline. It first conducts dynamic video segmentation based
    on transition similarity, selects salient tokens using [CLS]
    attention, and removes spatiotemporally redundant tokens through
    DPC-kNN compression. We evaluate $R\in\{25\%,15\%\}$ on both
    backbones. Results are reported in
    Tables~\ref{main-tab:main_results} and
    \ref{main-tab:supp_main_results} of the main paper.

    \item \textbf{DyCoke}~\cite{tao2025dycoke}
    \textbf{(CVPR 2025).}
    DyCoke first merges temporally redundant tokens across frames and
    then dynamically prunes less useful visual tokens from the KV cache
    during decoding. Following its method-specific setting, we evaluate
    DyCoke on both backbones at $R=32.1\%$. Results are reported in
    Tables~\ref{main-tab:main_results} and
    \ref{main-tab:supp_main_results} of the main paper.

    \item \textbf{HoliTom}~\cite{shaoholitom}
    \textbf{(NeurIPS 2025).}
    HoliTom combines temporal segmentation and spatiotemporal merging
    before the LLM with similarity-based token merging inside the LLM.
    We evaluate HoliTom on LLaVA-Video with a pre-LLM retention ratio
    of $R=15\%$. Results are reported in
    Table~\ref{main-tab:supp_main_results} of the main paper.

    \item \textbf{FLASHVID}~\cite{fanflashvid}
    \textbf{(ICLR 2026 Oral).}
    FLASHVID combines attention- and diversity-based token selection
    with tree-based spatiotemporal merging before the LLM and performs
    additional attention-based pruning inside the LLM. We evaluate
    $R\in\{15\%,25\%\}$ on both backbones. Results are reported in
    Tables~\ref{main-tab:main_results} and
    \ref{main-tab:supp_main_results} of the main paper.

\end{itemize}

\bibliography{references}